\pdfoutput=1
\documentclass[letterpaper, 10 pt, conference]{ieeeconf}
\IEEEoverridecommandlockouts
\usepackage{cite}
\usepackage{amsmath,amssymb,amsfonts}
\usepackage{algorithmic}
\usepackage{graphicx}
\usepackage[percent]{overpic}
\usepackage{textcomp}
\usepackage{xcolor}
\usepackage{xurl} 
\usepackage{float} 
\usepackage{capt-of}
\makeatletter
\let\NAT@parse\undefined
\makeatother
\usepackage[
colorlinks=true,
linkcolor=blue,
citecolor=blue,
filecolor=red,
urlcolor=blue]{hyperref}

\newcommand{\distributionstatement}{%
  [DISTRIBUTION STATEMENT A] Approved for public release and unlimited distribution.}
\makeatletter
\def\ps@distribution{%
  \def\@oddhead{}%
  \def\@evenhead{}%
  \def\@oddfoot{%
    \hfil{\normalfont\fontsize{8}{10}\selectfont\distributionstatement}\hfil}%
  \let\@evenfoot\@oddfoot
}
\makeatother

\def\BibTeX{{\rm B\kern-.05em{\sc i\kern-.025em b}\kern-.08em
    T\kern-.1667em\lower.7ex\hbox{E}\kern-.125emX}}

\newcommand{\benchname}{\mbox{\textbf{\textsc{DisasterWorld}}}}

\usepackage{booktabs}   
\usepackage{threeparttable}

\newcommand{\etal}{\textit{et al.}~}

\title{\LARGE \bf
\benchname: A Benchmark for Survivor Search\\ in Immediate Post-Disaster Response
}
\author{Krrish Jain$^{*1}$, Muyang Yan$^{*1}$, Steven Brewer$^{2}$, Wenshan Wang$^{1}$, Seungchan Kim$^{\dagger 1}$, Sebastian Scherer$^{\dagger 1}$%
\thanks{
$^{*}$Equal Contribution \hspace{5pt} $^{\dagger}$Equal Advising\protect\\{}%
$^{1}$Carnegie Mellon University Robotics Institute\protect\\{}%
$^{2}$Carnegie Mellon University Software Engineering Institute}%
}

\IEEEaftertitletext{%
\begin{minipage}{\textwidth}
\centering
\begingroup
\setlength{\fboxsep}{0pt}
\setlength{\fboxrule}{0.3pt}

\newcommand{\teaserrowlabel}[1]{\raisebox{0.083\textwidth}{\makebox[0.028\textwidth][c]{\rotatebox[origin=c]{90}{\scriptsize\sffamily\bfseries #1}}}}
\newcommand{\teaserlabel}[1]{\colorbox{black!75}{\strut\hspace{2pt}\textcolor{white}{\scriptsize\sffamily\bfseries #1}\hspace{2pt}}}
\par\noindent\makebox[\textwidth][s]{\teaserrowlabel{SIMULATION}\hfill%
\begin{overpic}[width=0.242\textwidth,trim=160bp 0 160bp 0,clip]{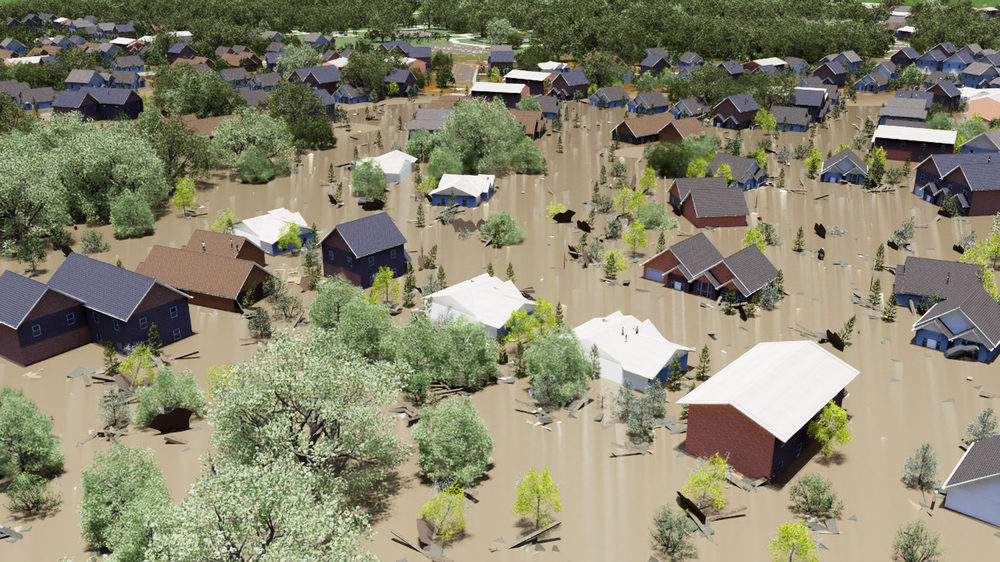}
\put(2,66){\teaserlabel{HURRICANE}}%
\end{overpic}\hfill%
\begin{overpic}[width=0.242\textwidth,trim=160bp 0 160bp 0,clip]{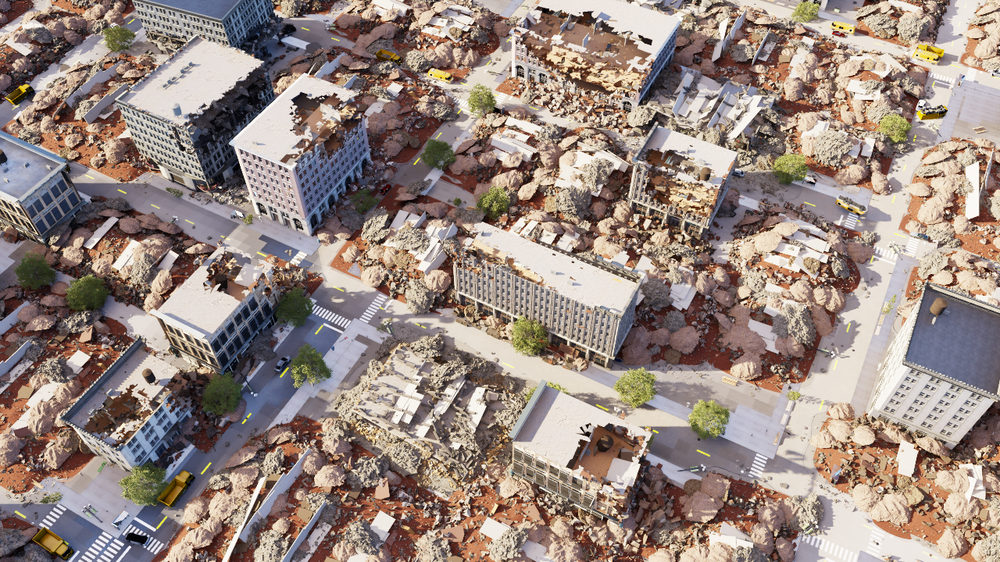}
\put(2,66){\teaserlabel{EARTHQUAKE}}%
\end{overpic}\hfill%
\begin{overpic}[width=0.242\textwidth,trim=172.9bp 19.3bp 172.9bp 0,clip]{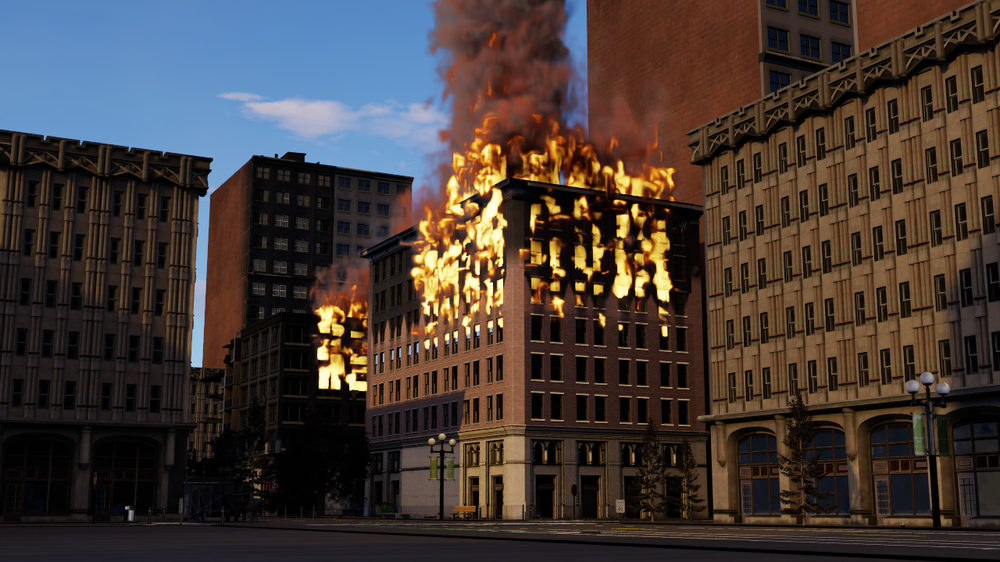}
\put(2,66){\teaserlabel{FIRE}}%
\end{overpic}\hfill%
\begin{overpic}[width=0.242\textwidth,trim=0 0 320bp 0,clip]{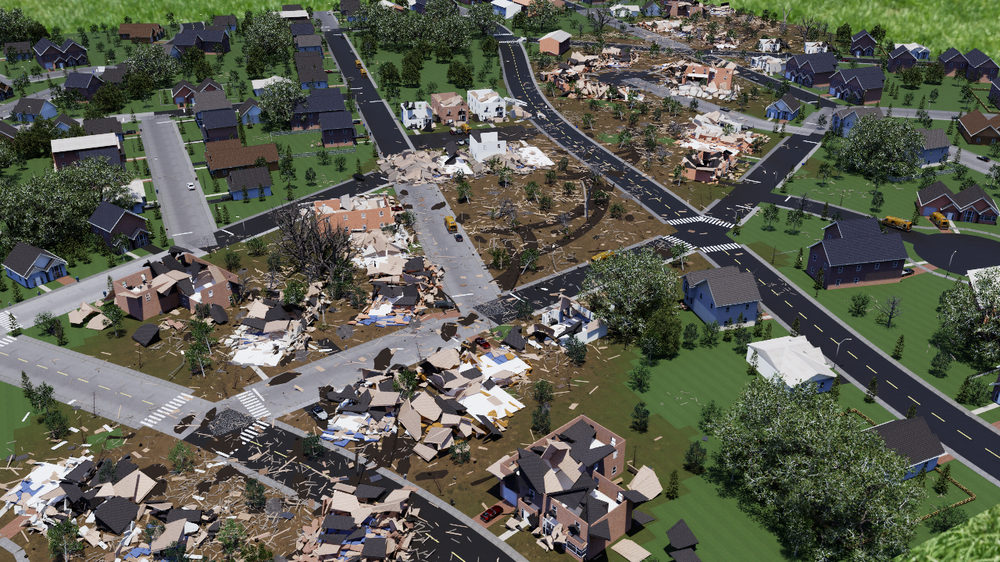}
\put(2,66){\teaserlabel{TORNADO}}%
\end{overpic}}\par
\vspace{0pt}
\par\noindent\makebox[\textwidth][s]{\teaserrowlabel{REAL}\hfill%
\includegraphics[width=0.242\textwidth,trim=124bp 0 124bp 0,clip]{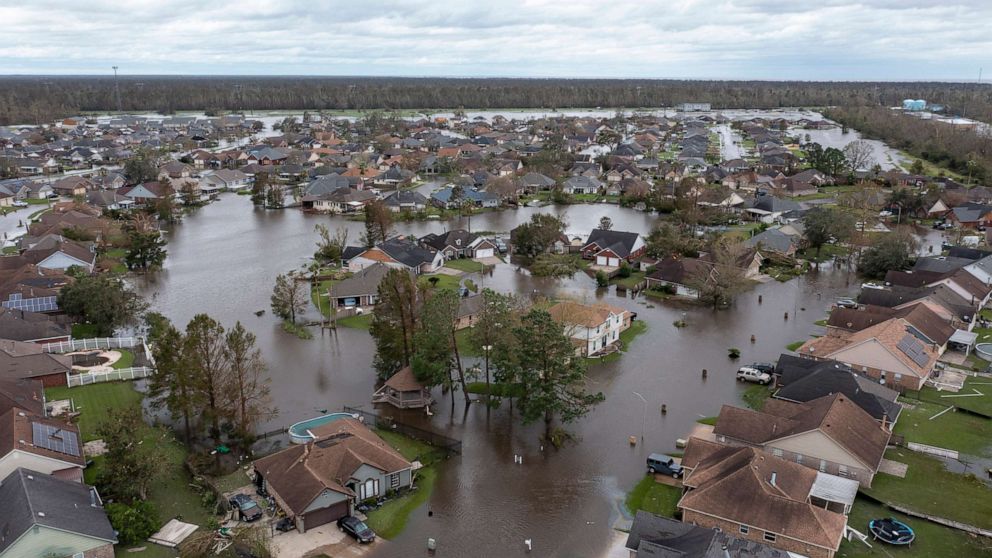}\hfill%
\includegraphics[width=0.242\textwidth,trim=164bp 68.4bp 164bp 68.4bp,clip]{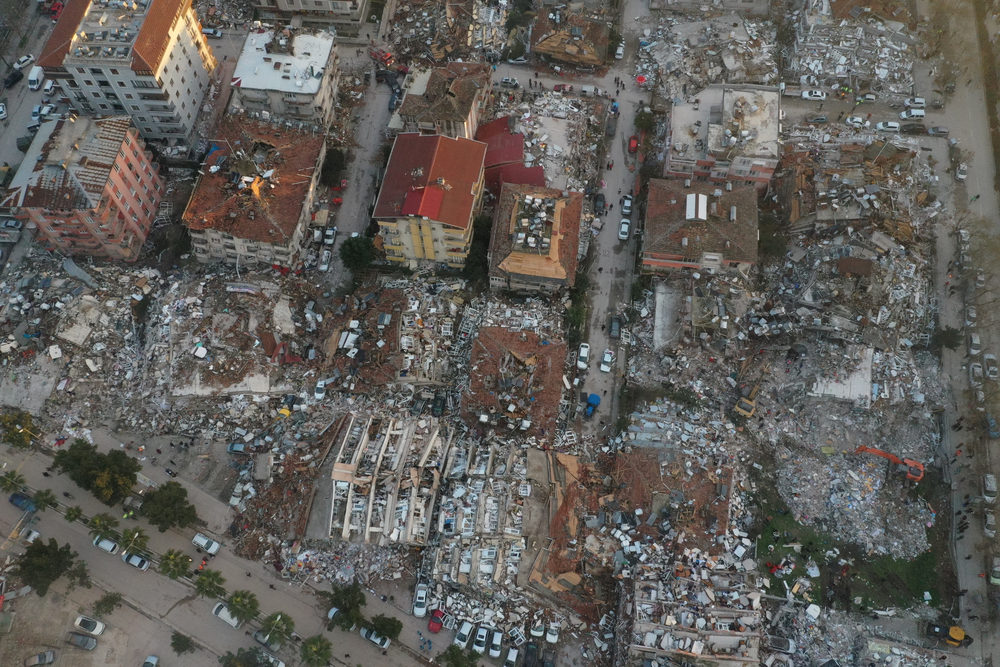}\hfill%
\includegraphics[width=0.242\textwidth,trim=0 156bp 349bp 104bp,clip]{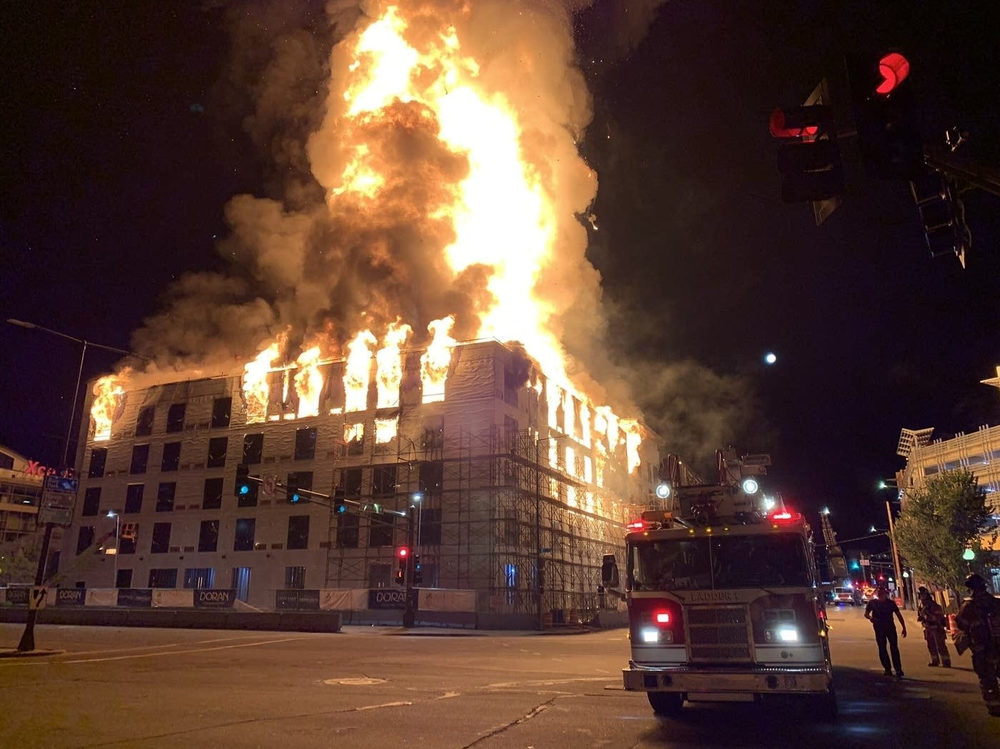}\hfill%
\includegraphics[width=0.242\textwidth,trim=31bp 0 31bp 0,clip]{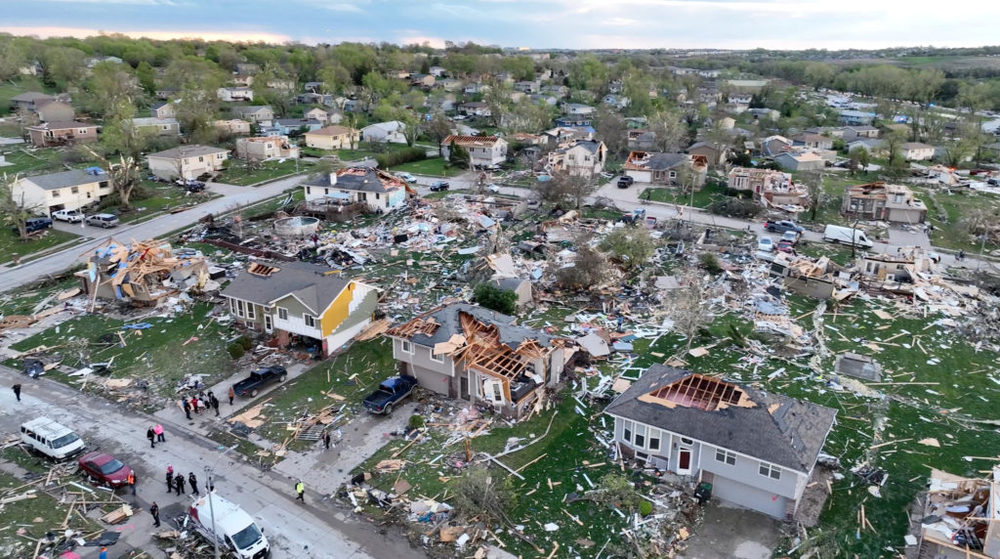}}\par
\endgroup

\captionof{figure}{Simulated disaster environments (top) paired with real events (bottom). From left, the pairs show hurricane, earthquake, fire, and tornado damage. The real photographs are from Hurricane Ida~\cite{ida_photo}, the Turkey--Syria earthquake~\cite{turkey_earthquake_photo}, a building fire in downtown St.~Paul~\cite{mpr_fire_photo}, and tornado damage in Nebraska and Iowa~\cite{pbs_tornado_nebraska_iowa}, respectively.}
\label{fig:teaser}
\end{minipage}\endgraf\vspace{12pt}%
}

\begin{document}
\maketitle
\thispagestyle{distribution}
\pagestyle{distribution}

\begin{abstract}
After a large-scale disaster such as an earthquake or fire, responders must locate survivors across areas that are too dangerous to search directly or too large to search quickly. Robotic systems could provide this capability at scale, yet full-system development and evaluation in large-scale disaster environments are challenging because realistic physical trials are dangerous and difficult to reproduce. We present \benchname{}, a benchmark for multi-target survivor search by a team of robots during the initial response phase. It provides procedurally generated scenes crossing 2 localities (urban and suburban), 4 disaster types (hurricane, tornado, fire, earthquake), and 3 damage levels, each paired with 5 sampled survivor configurations, for 120 released environments in total. Additional survivor configurations can be generated on demand without rebuilding the underlying scene. Scenes include physics-settled debris with active collision geometry and evidence-informed survivor locations, together with exact ground truth for survivors and damaged structures. By enabling repeatable multi-target search missions under a fixed mission budget across this range of settings, \benchname{} evaluates complete autonomy systems using time-sensitive measures of survivor discovery and path efficiency. Website: \textcolor{blue}{\href{https://disasterworld.github.io/}{disasterworld.github.io}} \end{abstract}

\section{Introduction}

First responders arriving in a disaster-affected area must quickly locate survivors who need assistance. Direct inspection can expose responders to collapsed structures, unstable debris, flooded streets, fire, and other hazards; affected areas may also be too large to search with limited personnel and equipment. Robot-assisted search offers a way to address both constraints: robots can enter hazardous areas ahead of human teams and extend the operational reach of a limited number of first responders.

Robots are already used by public-safety agencies for exactly this purpose, supporting search-and-rescue, situational awareness, and damage assessment in areas unsafe or inaccessible to personnel  \cite{dhs_uas_firstresponders}. Yet these deployments remain reliant on human operators: the U.S. Federal Aviation Administration's (FAA) 2023 survey of emergency-response uncrewed aircraft programs, for example, reports an average of 11.2 operators or remote pilots per program \cite{faa_suas_survey_2023}. As the number of robots grows, so does this coordination and staffing burden---a bottleneck that motivates autonomous search, where a team of ground or aerial robots can divide a large area without a pilot operating each vehicle, covering more ground and finding survivors faster.


Within robotics, autonomous mobile-robot research has largely developed along two axes: geometric exploration and mapping \cite{yamauchi1997frontier}, and semantic navigation toward an object-goal or language instructions \cite{chaplot2020object}---but scarcely in disaster environments or toward human survivors. A smaller number of efforts test autonomous search-and-rescue algorithms in a real robot setting, including physical competitions such as the DARPA Triage Challenge, which tasks robots with locating casualties in disaster scenes under a time limit \cite{darpa_dtc_rules_2026}. However, physical testing in disaster-like conditions is dangerous, expensive, hard to scale to many environments, and difficult to reproduce under controlled conditions.

Simulation offers a safer alternative, but existing simulators fall short. General-purpose simulators built for object-goal or vision-language navigation are not built around disaster-specific structural damage, debris, or human placement \cite{kolve2017ai2, savva2019habitat, xiao2025uav}. A large portion of work aimed at disaster settings addresses passive, offline perception over real satellite or UAV imagery, spanning classification \cite{kyrkou2020emergencynet}, segmentation \cite{rahnemoonfar2021floodnet, rahnemoonfar2023rescuenet}, and question answering \cite{al2026disastervqa}. Another line of work provides generated simulation assets for damaged scenes, but primarily focuses on mapping and dense 3D reconstruction rather than an agent that searches \cite{rubblesim, jeon2019disc}. ESARBench and RescueBench, meanwhile, provide an embodied benchmark, but are confined to a single robot searching for a single person in a general or natural rescue scenario, rather than a disaster-damaged environment \cite{esarbench, rescuebench}. None test the conditions that matter most for this task: multiple embodied robots visually searching for multiple human survivors across a disaster-damaged environment.

We address this gap with \benchname{}, a simulation benchmark purpose-built for autonomous, multi-robot search for human survivors in disaster settings. The benchmark procedurally generates urban and suburban scenes across four disaster types---earthquake, hurricane, tornado, and fire---at three damage intensities, with physics-settled debris and evidence-informed survivor placement grounded in government and standards agency reports \cite{efscale,hazushurricane}. We evaluate several object-goal navigation baselines, treating human survivors as the target class, on the resulting task suite, using time-sensitive progress metrics that reward locating survivors earlier within a fixed mission budget.



\begin{figure*}[t]
\centering
\input{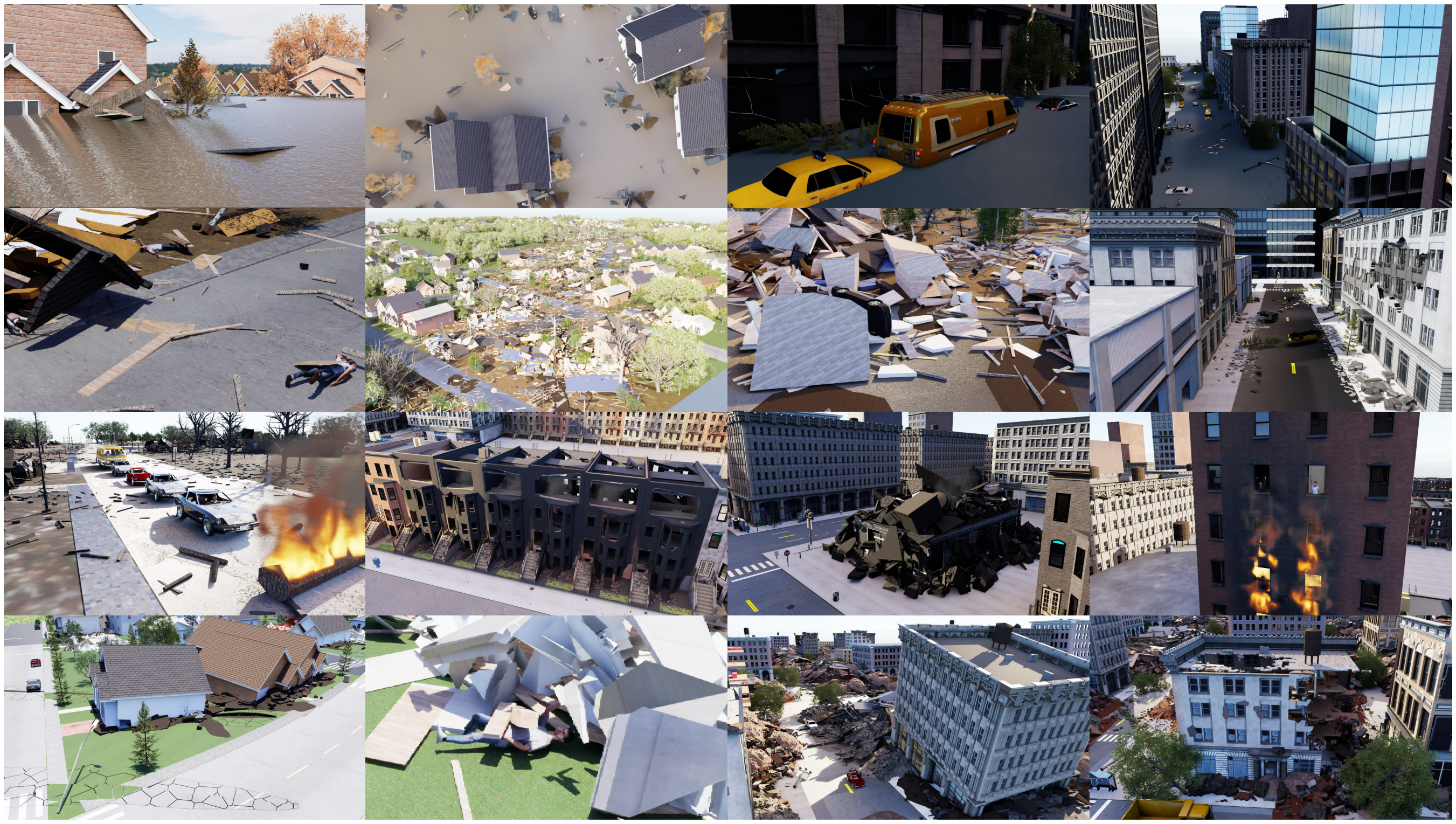}
\caption{Overview of the environments in \benchname{}. The benchmark spans
urban and suburban scenes with varied layouts, damage patterns and debris. Rows are grouped by event type from top to bottom: hurricane,
tornado, fire, and earthquake.}
\label{fig:dataset-collage}
\end{figure*}


\noindent Our contributions are: 
\begin{itemize} 
\item \textbf{A standardized task formulation for large-scale, multi-target, multi-robot search.} We formulate multi-robot survivor search as a repeatable benchmark for comparing complete multi-robot systems under fixed scene instances, target layouts, and mission budgets.
\item\textbf{An evidence-informed generator of disaster-affected scenes.} The generator produces disaster-affected urban and suburban scenes with physics-settled debris, collision geometry, and collapsed structures, across 4 disaster types (earthquake, tornado, fire, and hurricane) and 3 tuned damage intensities. Each scene is paired with 5 sampled survivor configurations, and users can sample more on demand without rebuilding the scene; we release 120 environments in total.
\item \textbf{A time-sensitive evaluation of multi-robot, multi-target search.} We frame multi-robot, multi-target survivor search as an extension of object-goal navigation and propose a time-sensitive metric that rewards locating survivors earlier within a fixed mission budget. We evaluate 5 baseline search policies on the resulting benchmark and report their scores. \end{itemize}

\section{Related Work}
\label{sec:related}

\subsection{Search-and-Rescue Robotics: Benchmarks and Resources}

Prior works have sought to build benchmarks for search and rescue with robots. One line of work sidesteps visual target detection; RoboCup Rescue's 2006 virtual competition used a small set of predefined USARSim worlds spanning outdoor accident and indoor fire/explosion scenarios \cite{usarsim}, in which ground robots explored, mapped, and located victims represented as radio-frequency identification tags rather than visually detected targets \cite{robocuprescue}. SAREnv likewise plans a robot's path from a pre-computed probability map of likely lost-person locations rather than onboard detection \cite{sarenv}.

A more recent line of work visually detects and navigates to a human target, but with a single robot searching for a single person, and not in disaster-damaged environments. ESARBench enables UAV search for a missing person, but across natural wilderness terrain (alpine, desert, snowfield, and coastal) rather than disaster-damaged ones \cite{esarbench}. RescueBench poses a rescue scenario with vision-language-conditioned single target localization, but in an intact, neighborhood-like setting, and does not address searching for survivors across a large, disaster-damaged area \cite{rescuebench}.

A third type of work provides damaged or hazardous scenes but does not evaluate autonomous survivor search. RubbleSim generates physics-based rubble piles, similar in spirit to ours, for mapping, perception, and SLAM, rather than survivor search \cite{rubblesim}; AiRobSim provides damaged environments for joystick-based teleoperation, evaluating operator training rather than autonomous search \cite{airobsim}. HAZARD and Mittal \etal do define an autonomous search in damaged or hazardous scenes, but for dynamic objects and landing sites, respectively, rather than survivors \cite{zhou2024hazard, mittal2019vision}. None defines a multi-target survivor search task, nor an outcome-based evaluation framework, for disaster-affected environments.

Taken together, no existing benchmark combines disaster-damaged geometry, onboard visual detection of multiple human targets, and a standardized, outcome-based task for comparing complete multi-robot search systems. \benchname{} is designed to close exactly this gap.

\subsection{Passive Disaster Perception and Reasoning}

A broader body of work builds disaster datasets from imagery captured by real satellites or UAVs, but focuses on passive perception or offline tasks rather than constructing an environment in which an agent moves and acts. This spans disaster-type classification \cite{kyrkou2020emergencynet}, object detection \cite{pi2020convolutional}, human detection \cite{valarmathi2023human, nihal2024uav}, and semantic segmentation \cite{rahnemoonfar2021floodnet, rahnemoonfar2023rescuenet}, through to more recent question-answering with vision-language models \cite{zhang2026disasterbench, al2026disastervqa}. Other work generates 3D disaster scenes, but as a low-level dense-prediction benchmark rather than for embodied search \cite{jeon2019disc}. While the underlying imagery is often captured by real robot platforms, evaluation across all of these lines of work is passive and open-loop: it is scored on a fixed batch of images, scenes, or questions, rather than through an agent whose actions determine what it observes next. This leaves active perception and closed-loop search in disaster-affected environments as an open research gap.

\subsection{Object-Goal Navigation and Its Evaluation}

Object-goal navigation offers a paradigm of locating a search target whose location is initially unknown: an agent must locate an instance of a target category using onboard sensing. Conventional object-goal navigation has largely been studied in indoor benchmarks such as AI2-THOR~\cite{kolve2017ai2} and Habitat~\cite{savva2019habitat}, where agents search for a fixed, closed set of semantic class labels\cite{chaplot2020object}. A more recent line of work leverages advances in foundation models to enable zero-shot, open-vocabulary object-goal navigation \cite{vlfm}, and has begun to extend the task beyond indoor settings to outdoor and aerial environments \cite{raven, xiao2025uav}.

In disaster response, however, the search target is effectively fixed to a single category---human survivors---so the open-vocabulary breadth of the target class is not the relevant axis of difficulty. What matters instead is finding multiple instances of that target quickly, using a team of robots operating under a mission time budget. Multi-Object Navigation (MultiON) \cite{multion} extends object-goal navigation from a single target to multiple target instances, and introduces partial completion metrics---Progress and Progress-weighted Path Length (PPL)---which have since been adopted by outdoor aerial work as well \cite{raven}. We employ this evaluation lens but extend it further, by proposing \textit{time-sensitive} metrics for multi-target search by a team of robots that reward finding survivors earlier within a fixed mission budget rather than only measuring eventual completion. Combined with procedurally generated, disaster-damaged scene geometry, this time-sensitive, multi-target formulation of object-goal navigation captures an evaluation setting that disaster response requires and that no existing object-goal navigation benchmark provides.

\section{Task Formulation}
\label{sec:task}

\benchname{} formulates multi-target human survivor search as a multi-instance search task in a static disaster-affected environment, supporting both ground and aerial robots. Within a mission time budget $T$, a team of robots must visually locate and report as many instances of the \emph{person} class as possible. The team shares a global coordinate frame; at the start of an episode, each robot knows its own starting pose and may optionally receive a search-area boundary.

During the episode, each robot receives onboard RGB-D observations and estimated vehicle state, including its pose, at each decision step. No prior occupancy or semantic map, scene geometry, damage annotation, survivor count, survivor location, or other simulator-only state is available to the policy. Robots may operate independently, exchange messages directly, or use a centralized policy, but all coordination information, including maps, detections, and search assignments, must be derived from the permitted inputs.

At each decision step, the team policy selects the next navigation objective for each robot. When a robot visually detects a survivor, the policy emits a detection record in the benchmark's JSON format containing the detection timestamp and the survivor's estimated world-frame location. The evaluator compares reported survivor locations with ground-truth annotations containing the 3-D bounding boxes and world-frame positions of all survivors. A survivor receives discovery credit at the earliest valid report from any robot, as described in Section~\ref{sec:metrics}.

\section{The \benchname{} Benchmark}
\label{sec:benchmark}
\begin{figure*}[t]
\centering
\includegraphics[width=\textwidth]{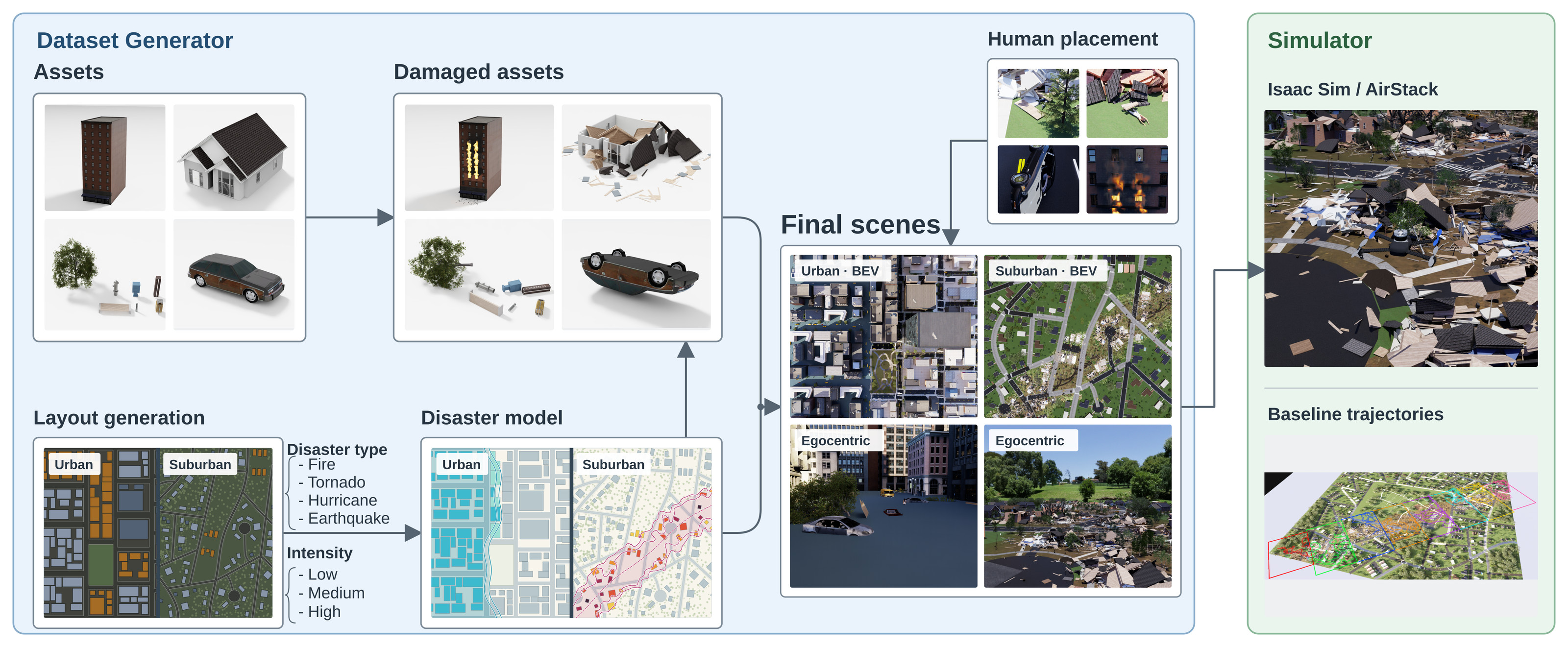}
\caption{Overview of the dataset generation and simulation pipeline. Assets,
procedural layouts, disaster models, and survivor placements are combined to
produce the final scenes. These scenes support robot simulation in Isaac Sim
and AirStack.}
\label{fig:pipeline}
\end{figure*}

This section describes how the benchmark environments are generated
and provided for evaluation. We present the dataset's scene and damage variations
(\ref{sec:benchmark-grid}), disaster models
(\ref{sec:disaster-models}), procedural scene generation
(\ref{sec:scene-generation}), survivor placement and ground-truth annotations
(\ref{sec:target-ground-truth}), and simulation platform with robot interface
(\ref{sec:simulation-interface}).

\subsection{Design Grid and Survivor Placement}
\label{sec:benchmark-grid}
The benchmark design crosses 4 disaster types---fire, tornado, earthquake, and
hurricane---with 2 locality classes (urban and suburban), and 3 intensity levels, yielding 24 distinct geometries. Each scene covers a $1\,\mathrm{km}\times1\,\mathrm{km}$ region. Within each disaster type and locality, the 3 intensity levels are generated from different layout seeds and disaster parameters. Damage levels are defined separately for each disaster type, informed by published damage descriptions and event models (\ref{sec:disaster-models}). After each damaged geometry is fixed, the placement generator samples human survivor locations, poses, and occlusions from event-informed categories derived from post-event studies and agency reports. The benchmark provides 5 sampled human-placement variants for each of the 24 damaged geometries, yielding $24\times5=120$ environments. Users can generate additional human survivor placement variants without changing the underlying layout or damage.


\subsection{Disaster Models}
\label{sec:disaster-models}

The benchmark includes four event models: fire, tornado, hurricane, and
earthquake. Each model defines a spatial damage intensity over an 
intact layout. Local intensity is combined with object type,
construction, and environmental conditions to assign structural damage states. Here $(x,y)$ are horizontal coordinates in metres.
The smoothstep function $S(u)=3u^2-2u^3$ provides smooth transitions between
constant damage or depth levels, where $u\in[0,1]$ is normalized distance
across the transition region.

\textbf{Fire.}
The fire footprint is represented as a wind-oriented ellipse whose
length-to-breadth ratio depends on the wind parameter. Following established
wildfire-growth models, we express the ratio in parameterized form as

\begin{equation}
LB(U) = a_1 e^{b_1 U} + a_2 e^{-b_2 U} - a_0,
\end{equation}

where $LB$ is the major-to-minor axis ratio, $U$ is wind speed in the
adopted model's units, and $a_0,a_1,a_2$ and $b_1,b_2$ are empirical
shape and wind-sensitivity coefficients taken from the wildfire-growth model
\cite{farsite}. The footprint expands from an
ignition region, and objects within it receive fire-related damage according
to their location and construction. The resulting scene includes burned
structures, vegetation damage, smoke, and active fire effects.

\textbf{Tornado.}
Post-event studies show that tornado damage is concentrated along a track,
with severity decreasing away from its center
\cite{nistjoplin}. We represent this using
along-track coordinate $a(x,y)$ and signed lateral distance $c(x,y)$ from a
meandering centerline. With local track half-width $h(a)$ and boundary
perturbation $\eta(x,y)$, we define the normalized cross-track distance

\begin{equation}
q(x,y) = \frac{|c(x,y)|+\eta(x,y)}{h(a(x,y))},
\end{equation}

Before boundary perturbation, $q=0$ denotes the centerline and $q=1$ the
track edge. The fraction $\alpha\in[0,1)$ of the half-width defines the
maximum-damage core ($q\leq\alpha$); the normalized damage profile $\phi$ is

\begin{equation}
\phi(q) =
\begin{cases}
1, & q \leq \alpha,\\
1-S\left(\dfrac{q-\alpha}{1-\alpha}\right),
& \alpha < q < 1,\\
0, & q \geq 1.
\end{cases}
\end{equation}

Damage to the scene follow the Enhanced Fujita Scale and post-event
studies \cite{efscale,nistjoplin}.

\textbf{Hurricane.}
Hurricane damage is represented as broad wind exposure with small spatial
variation:

\begin{equation}
\begin{aligned}
G_H(x,y) ={}& G_0\bigl(1-R_c(x,y)\bigr) \\
&+ A_s\sin\left(\frac{2\pi s(x,y)}{\lambda_s}\right)
+ \epsilon_H(x,y).
\end{aligned}
\end{equation}

where $G_H,G_0$ are local and baseline gust speeds (m/s), $R_c$ is a
fractional coastal reduction, $A_s$ is the modulation amplitude (m/s),
$s(x,y)$ is distance along the modulation axis, $\lambda_s$ is its wavelength,
and $\epsilon_H$ is a spatially correlated gust perturbation (m/s).
Inundation uses an irregular flood-front position $x_f(y)$:

\begin{equation}
d_H(x,y) =
d_{\max}S\left(
\operatorname{clip}\left(\frac{x_f(y)-x}{w},0,1\right)
\right),
\end{equation}

where $d_H,d_{\max}$ are local and maximum water depths (m), and $w>0$
is the transition width (m); depth increases toward $x<x_f(y)$.
Hurricane and flood-hazard studies inform these components and settings
\cite{hazushurricane,nistkatrina,saffirsimpson}.

\textbf{Earthquake.}
Earthquake damage decreases radially from an epicenter. Let
$r(x,y)$ denote the Euclidean horizontal distance from the epicenter;
the benchmark intensity is

\begin{equation}
I_E(r) =
\begin{cases}
I_{\max}, & r \leq R,\\
I_{\max}\left[1-S\left(\dfrac{r-R}{F}\right)\right],
& R < r < R+F,\\
0, & r \geq R+F,
\end{cases}
\end{equation}

where $I_E$ is a damage-intensity score with peak $I_{\max}$,
$R$ is the inner affected radius, and $F>0$ is the transition width.
The resulting intensity is combined with construction type
and site conditions to assign damage such as facade failure, soft-storey
failure, collapse, and foundation settlement, informed by engineering guidance
\cite{christchurch_geotech}. The three benchmark levels use damage descriptions
from the revised Modified Mercalli intensity scale as qualitative guidance
\cite{usgs_mmi} for damage levels at different intensities.



\subsection{Procedural Generation with Physics-Based Damage}
\label{sec:scene-generation}
Figure~\ref{fig:pipeline} summarizes the generation and simulation pipeline.
Scene generation begins with a seeded 2-D layout of roads, parcels, buildings,
vegetation, vehicles, and public spaces. The selected disaster model then determines
where damage occurs, and the corresponding changes are applied to the buildings and
other scene elements. Physics simulation settles displaced objects and debris before
the resulting geometry is fixed. 

The 3-D scenes are assembled from assets in the Unreal Engine/Fab ecosystem and Objaverse-XL\cite{deitke2023objaverse}. Their
urban and suburban layouts are generated from summary statistics derived from
OpenStreetMap data, including road structure, parcel density, building footprints,
and public-space distribution, rather than copied from a single real location
\cite{openstreetmap}. These layouts provide the base scene to which the event-specific
damage model and physics simulation are applied.

\subsection{Target Placement and Ground Truth}
\label{sec:target-ground-truth}
Survivors are added after the damaged geometry is fixed. Placement is informed
by post-event studies and agency reports, such as the NIST Camp Fire investigation
\cite{nistcampfire}. Placement locations are sampled near damaged structures, debris,
evacuation routes, and shelters. Figure~\ref{fig:survivor-examples}
illustrates various survivor and locations.

Annotations are generated directly from the same records used to create the scene.
Each task is exported as a USD scene bundled with json files containing the exact 3-D locations, extents,
poses, semantic labels, and attributes of survivors and other scene elements.

\subsection{Simulation Platform and Robot Interface}
\label{sec:simulation-interface}
The generated scenes, survivor annotations, and detection-report interface are designed to be independent of a particular robot platform. NVIDIA Isaac Sim provides the underlying physics simulation, including rigid-body dynamics, contacts, collisions, and simulation of robot bodies, joints, and onboard sensors. Consequently, the benchmark can support both ground and aerial robots, with users supplying the corresponding robot model, sensor configuration, and motion interface.

For aerial-robot evaluation, we provide a ready-to-use configuration built on AirStack~\cite{airstack}, which provides full-stack integration with Isaac Sim, including vehicle simulation, sensing, planning, and control.

\section{Evaluation and Experiments}
\label{sec:experiments}
\subsection{Metrics}
\label{sec:metrics}

\subsubsection{Detection-report matching}
The evaluator matches timestamped detection reports to ground-truth survivors. Each survivor is matched once, to
the earliest valid report from any robot. Duplicate reports and false positives
receive no discovery credit.

\subsubsection{Primary metric: time-integrated progress}
In disaster response, locating survivors in time can mean the difference between
life and death. We therefore propose time-integrated progress (TIP) as the primary
metric, rewarding both the number of survivors located and how early
they are found. For episode $i$, TIP is the normalized area under the progress curve,
\begin{equation}
\mathrm{TIP}_i = \frac{1}{T}\int_{0}^{T} P_i(t)\,\mathrm{d}t = 1 -
\frac{1}{N_i}\sum_{j=1}^{N_i}\frac{t_{ij}}{T},
\label{eq:tip}
\end{equation}
where $P_i(t)$ is the fraction of the $N_i$ survivors located by time $t$, $T$ is
the simulated mission time budget, and $t_{ij}$ is the earliest valid report of
survivor $j$ from any robot. Survivors not located are assigned $t_{ij}=T$.
We report the mean over $M$ episodes,
$\mathrm{TIP}=\frac{1}{M}\sum_i\mathrm{TIP}_i$.


\subsubsection{Secondary metrics}
We report Progress and Progress-weighted Path Length (PPL) \cite{multion}
alongside TIP.

\textbf{Progress} measures the fraction of survivors located by the end of the
mission, regardless of when they were found:
\begin{equation}
\mathrm{Prog} = \frac{1}{M}\sum_{i=1}^{M} \frac{k_i}{N_i}, \label{eq:prog}
\end{equation}
where $k_i$ is the number of survivors located out of $N_i$ in episode $i$,
averaged over $M$ episodes.

\textbf{PPL} combines search completion with travel efficiency, rewarding methods
that locate survivors using shorter routes:
\begin{equation}
\mathrm{PPL} = \frac{1}{M}\sum_{i=1}^{M} \frac{k_i}{N_i}\cdot\frac{d_i}{\max(p_i,
d_i)},
\label{eq:ppl}
\end{equation}
where $p_i$ is the total distance traveled by the robot team and $d_i$ is the
minimum total length of collision-free routes from their starting poses that
collectively visit the survivors found.

\begin{figure}[t]
\centering
\includegraphics[width=0.5\textwidth]{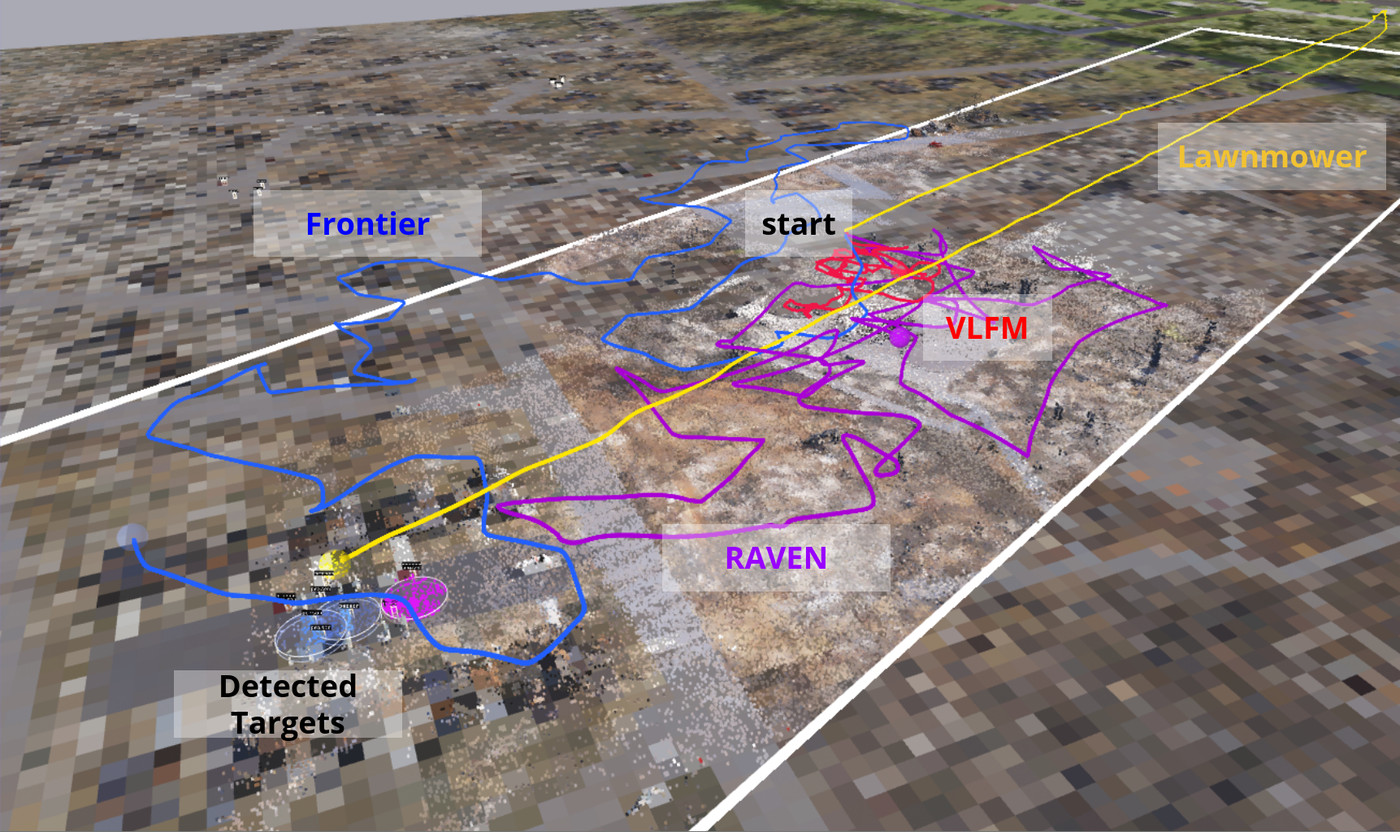}
\caption{Search trajectories of Lawnmower, Frontier, VLFM, and RAVEN in Suburban Fire for one robot. }
\label{fig:trajectories}
\end{figure}



\raggedbottom
\subsection{Experimental Setup}
For each combination of disaster type, damage level, and setting, we select one survivor arrangement, yielding 24 of the dataset's 120 tasks; all methods are evaluated on this same fixed subset. We use AirStack as the autonomy stack for our experiments with aerial robot teams \cite{airstack}. Each mission has a budget of 600 seconds of simulated search time.

\subsection{Baselines}

We evaluate 5 search policies spanning systematic coverage, geometric exploration, and semantic object-goal navigation. They use the same RGB-D observations, search bounds, and waypoint-following stack. Experiments use teams of 8 aerial robots. All policies restrict each robot's search goals to a fixed assigned area, except Co-NavGPT, which coordinates search across the full region jointly. Our VLFM adaptation uses YOLO-World~\cite{cheng2024yolo} for target detection. We equip Frontier and Lawnmower with the same detector to provide a consistent survivor-detection mechanism across these methods.

\begin{itemize} \item \textbf{Lawnmower coverage.} The search region is divided into areas, one per robot; each robot sweeps its area along parallel, boustrophedon paths. \item \textbf{Frontier exploration.} Each robot selects frontiers to maximize coverage\cite{yamauchi1997frontier}. \item \textbf{VLFM.} Vision-Language Frontier Maps scores frontiers by language-conditioned value minus a distance penalty \cite{vlfm}; our aerial adaptation scores tiled RGB views with the BLIP-2 image--text matching head \cite{blip2}. The policy restarts after each discovery, ignoring prior detections, to pursue new targets within the same mission. \item \textbf{Co-NavGPT.} A generative vision-language model jointly assigns numbered frontiers across the team over a merged map \cite{conavgpt}. \item \textbf{RAVEN.} Each robot maintains an open-set semantic map using voxels and boundary rays, switching between ray- and voxel-based search \cite{raven,rayfronts}. \end{itemize}

\subsection{Results}

We evaluate the search methods across 24 scenes containing 1,122 survivors.
Each team comprises 8 robots operating under a 600-second mission budget.
Table~\ref{tab:results} summarizes overall performance. Frontier achieves a
mean TIP of 2.286\% and Progress of 3.721\%, compared with 1.915\% and
2.702\% for VLFM. Lawnmower and Co-NavGPT achieve lower Progress, at
0.938\% and 0.105\%, respectively. RAVEN achieves the highest TIP and
Progress, at 3.504\% and 5.360\%, respectively.
Frontier achieves the highest PPL, at 0.001782, compared with 0.001443 for RAVEN.
The low PPL scores further motivate improvements in search planning and
multi-robot coordination alongside detection, so that teams locate more
survivors while using their combined travel efficiently.

\begin{table}[t]
\centering
\caption{Mean performance over 24 tasks with 8 robots and a 600-second mission budget. TIP and Progress are percentages; PPL is dimensionless.}
\label{tab:results}
\small
\setlength{\tabcolsep}{4pt}
\begin{tabular}{lccc}
\toprule
Baseline & TIP (\%) $\uparrow$ & Prog.\ (\%) $\uparrow$ & PPL $\uparrow$ \\
\midrule
Lawnmower coverage                 & 0.273 & 0.938 & 0.000393 \\
Frontier exploration \cite{yamauchi1997frontier} & 2.286 & 3.721 & 0.001782 \\
VLFM \cite{vlfm}                   & 1.915 & 2.702 & 0.001515 \\
Co-NavGPT \cite{conavgpt}          & 0.077 & 0.105 & 0.000045 \\
RAVEN \cite{raven}                 & 3.504 & 5.360 & 0.001443 \\
\bottomrule
\end{tabular}
\end{table}

Table~\ref{tab:survivor-condition-results} shows lower discovery rates for
partially obstructed survivors than for unobstructed survivors across all
5 methods. Frontier locates 10.32\% of unobstructed survivors and
2.69\% of partially obstructed survivors; the corresponding rates for VLFM
are 8.20\% and 1.61\%. RAVEN locates 5.56\% and 4.17\%, respectively.
These categories distinguish exposed placements from
survivors partially concealed by structures, vehicles, debris, or water.

\begin{figure}[!t]
\centering
\input{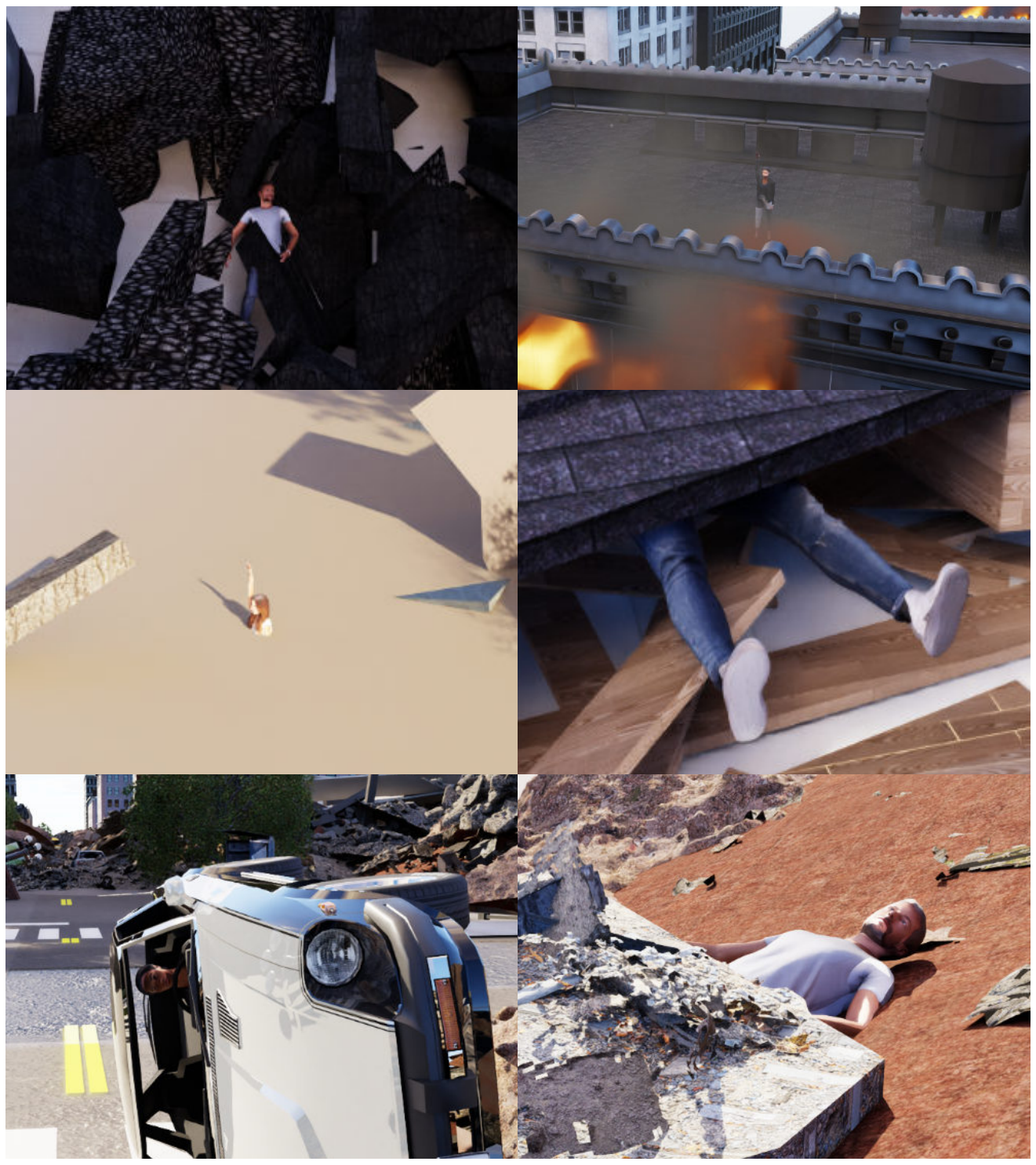}
\caption{Examples of survivor placements near fire, in floodwater, beneath rubble,
and inside an overturned vehicle.}
\label{fig:survivor-examples}
\end{figure}

Performance also varies with survivor pose (Table~\ref{tab:pose-results}).
Figure~\ref{fig:survivor-examples} illustrates how survivor poses and surrounding
structures, vehicles, rubble, and water affect the visible portions of the body.
Frontier locates 10.32\% of upright survivors but only 0.90\% of survivors
lying on the ground. VLFM achieves its highest discovery rate for seated
survivors, at 12.40\%, while recording no discoveries among survivors lying
on the ground. RAVEN locates 4.14\% of survivors lying on the ground,
the highest rate among the evaluated methods for this pose.
None of the 5 methods locates a crouched survivor,
although this category contains only 6 instances. These differences reflect which areas the robots explore
and the views they obtain, as well as their ability to recognize and localize
survivors.

The limited performance of established exploration and object-goal navigation
methods on \benchname{} highlights the challenges of extending these approaches
to disaster response and motivates autonomy systems tailored to survivor search
in damaged environments.

\begin{table}[H]
\centering
\caption{Survivor discovery rate by placement-defined obstruction.}
\label{tab:survivor-condition-results}
\small
\setlength{\tabcolsep}{4pt}
\begin{tabular}{lcc}
\toprule
Method & Unobstructed (\%) & Partially obstructed (\%) \\
 & \multicolumn{1}{c}{\scriptsize (378)} & \multicolumn{1}{c}{\scriptsize (744)} \\
\midrule
Frontier & 10.32 & 2.69 \\
Lawnmower & 1.59 & 0.54 \\
VLFM & 8.20 & 1.61 \\
Co-NavGPT & 0.53 & 0.00 \\
RAVEN & 5.56 & 4.17 \\
\bottomrule
\end{tabular}
\end{table}

\begin{table}[H]
\centering
\caption{Survivor discovery rate by pose. Leaning denotes figures leaning out of windows.}
\label{tab:pose-results}
\scriptsize
\setlength{\tabcolsep}{1.5pt}
\begin{tabular}{lccccc}
\toprule
Method & Upright (\%) & Seated (\%) & \mbox{Lying down (\%)} & Leaning (\%) & Crouched (\%) \\
 & \multicolumn{1}{c}{\scriptsize (339)} & \multicolumn{1}{c}{\scriptsize (121)} & \multicolumn{1}{c}{\scriptsize (556)} & \multicolumn{1}{c}{\scriptsize (100)} & \multicolumn{1}{c}{\scriptsize (6)} \\
\midrule
Frontier & 10.32 & 9.92 & 0.90 & 7.00 & 0.00 \\
Lawnmower & 0.59 & 1.65 & 0.54 & 3.00 & 0.00 \\
VLFM & 7.37 & 12.40 & 0.00 & 3.00 & 0.00 \\
Co-NavGPT & 0.59 & 0.00 & 0.00 & 0.00 & 0.00 \\
RAVEN & 5.01 & 9.09 & 4.14 & 1.00 & 0.00 \\
\bottomrule
\end{tabular}
\end{table}

\section{Conclusion}
We present \benchname{}, a simulation benchmark for multi-target survivor
search by robot teams during initial disaster response. The benchmark combines
urban and suburban layouts, event-specific damage, physics-settled
debris, and evidence-informed survivor placements with exact ground-truth
annotations. IsaacSim provides realistic onboard sensor simulation and AirStack provides
an autonomy interface shared with physical robots.
Its procedural tools support additional survivor arrangements,
extending the evaluation suite without rebuilding the damaged environments.

Evaluation of five baseline methods shows that survivor discovery and search
efficiency remain limited across the evaluated systems, highlighting substantial
room for improvement in autonomous disaster search. Repeatable missions and
measures of discovery time, search completion, and travel efficiency support
studying how search decisions and perception jointly affect mission success
under a limited time budget. The current evaluation uses fixed damaged geometry and simulated
robot teams; evolving hazards and physical-robot validation remain directions
for future work.


\section*{ACKNOWLEDGMENTS}

\begingroup
\small
Copyright 2026 Carnegie Mellon University.

This material is based upon work supported by the Department of War under Air Force Contract No. FA8702-15-D-0002 with Carnegie Mellon University for the operation of the Software Engineering Institute, a federally funded research and development center.

References herein to any specific entity, product, process, or service by trade name, trademark, manufacturer, or otherwise, does not necessarily constitute or imply its endorsement, recommendation, or favoring by Carnegie Mellon University or its Software Engineering Institute nor of Carnegie Mellon University - Software Engineering Institute by any such named or represented entity.

[DISTRIBUTION STATEMENT A] This material has been approved for public release and unlimited distribution. Please see Copyright notice for non-US Government use and distribution.

This work is licensed under CC BY-NC-SA 4.0 ({\urlstyle{same}\url{https://creativecommons.org/licenses/by-nc-sa/4.0/?ref=chooser-v1}}). DM26-1099.

This work was also supported by Defense Science and Technology Agency (DSTA) under Contract \#DST000EC124000205.
\par
\endgroup

\bibliographystyle{IEEEtran}
\begingroup
\emergencystretch=1em
\bibliography{references}
\endgroup

\end{document}